\documentclass[letterpaper]{article} 
\usepackage{aaai2027}  
\usepackage[hyphens]{url}  
\usepackage{graphicx} 
\usepackage{natbib}  
\usepackage{caption} 
\usepackage{algorithm}
\usepackage{algpseudocode}
\usepackage{url}            
\usepackage{booktabs}       
\usepackage{amsfonts}       
\usepackage{nicefrac}       
\usepackage{microtype}      
\usepackage{xcolor}         
\usepackage{graphicx} 
\usepackage{amsmath,amsthm}
\usepackage{amsfonts} 
\usepackage{multirow}
\usepackage{siunitx}   
\usepackage{soul}
\usepackage{subfigure}
\newtheorem{theorem}{Theorem}

\newtheorem{lemma}{Lemma}

\newtheorem{assumption}{Assumption}

\usepackage{newfloat}
\usepackage{listings}
\DeclareCaptionStyle{ruled}{labelfont=normalfont,labelsep=colon,strut=off} 
\floatstyle{ruled}
\newfloat{listing}{tb}{lst}{}
\floatname{listing}{Listing}

\usepackage{booktabs}

\title{Learning Stochastic Treatment Effects\\ under Incremental Propensity Score Intervention}
\author{
    Qiang Huang\textsuperscript{\rm 1}, Jin Tian\textsuperscript{\rm 1}\\
}
\affiliations{
    \textsuperscript{\rm 1}Mohamed bin Zayed University of Artificial Intelligence
\\
\{qiang.huang, jin.tian\}@mbzuai.ac.ae

}

\begin{document}

\maketitle

\begin{abstract}
Stochastic interventions provide a flexible framework for causal effect estimation when deterministic treatment assignment is infeasible or scientifically undesirable. In many medical and policy applications, interventions seek to modify the probability of treatment rather than assign a uniform treatment decision. This paper studies incremental propensity score interventions, which multiplicatively shift the odds of treatment while preserving the stochastic nature of the observational policy. We formalize two policy-relative estimands: the Stochastic Average Treatment Effect (SATE), which quantifies the population-level change in expected outcomes under an incremental stochastic policy relative to the observed policy, and the Stochastic Conditional Average Treatment Effect (SCATE), which characterizes heterogeneous effects across covariate profiles. When the propensity score is known, we derive an efficient influence function (EIF)-based SATE estimator that corrects outcome regression error through residual adjustment. When the propensity score is unknown, we introduce a representation-learning framework that decomposes the covariates into three role-specific components, allowing more reliable estimation of the nuisance functions for the SATE estimation. For SCATE, we construct an EIF-based pseudo-outcome whose conditional expectation equals the target effect and estimate this conditional expectation through cross-fitted regression. Extensive experiments on simulated and real-world data demonstrate that the proposed framework improves both SATE and SCATE estimation task under incremental propensity score interventions.

\end{abstract}


\section{Introduction}
In many causal problems, the scientific question of interest is not what would happen if the individual were deterministically assigned to treatment or control \cite{gutman2015estimation,yao2021survey}, but how outcomes would change if the treatment assignment mechanism were shifted in a policy-relevant manner \cite{diaz2013assessing,kennedy2019nonparametric}. Such questions often arise in public policy \cite{lechner2023causal}, education \cite{heckman2018returns}, economics \cite{maziarz2020philosophy}, and healthcare \cite{glass2013causal}, where interventions often modify the likelihood of an action rather than impose a uniform decision on every unit \cite{diaz2013assessing,naimi2021incremental}. These interventions are naturally formulated as soft or stochastic interventions, which replace the observed treatment assignment mechanism with a modified probabilistic policy.

A particularly appealing class of stochastic interventions is the incremental propensity score intervention \cite{kennedy2019nonparametric, duong2021stochastic, bonvini2023incremental}. Rather than setting treatment deterministically, an incremental intervention
multiplies the observational odds of treatment by a prespecified factor, yielding a smooth and interpretable policy. For example, a health system may ask how future cardiovascular outcomes would change if the odds that physicians prescribe statins were increased by 50\% \cite{austin2006comparison}, while still allowing treatment decisions to depend on patient characteristics and clinical judgment. Analogous questions arise in many domains, such as criminology, social policy and diversity science \cite{taubman2009intervening,haneuse2013estimation,jacobs2024incremental,loh2024incremental}, when policies seek to encourage or discourage an action without overriding the decision process of each unit.

Despite the practical relevance of the incremental propensity score intervention \cite{munoz2012population,sarvet2023longitudinal,loh2025rethinking}, estimating its causal effect remains underexplored and challenging \cite{kennedy2019nonparametric}. Unlike traditional treatment effects \cite{rubin1974estimating,winship1999estimation}, such as ATE  which only need to compare the potential outcomes under deterministic intervention regimes \cite{guo2020survey,jiao2024causal}, the causal effect under such incremental intervention depends jointly on the potential outcome model and the propensity score mechanism that defines the shifted policy \cite{kennedy2019nonparametric,drake1993effects}. Consequently, this dependence creates an estimation challenge: propensity score error affects not only the adjustment component of an estimator, but also the incremental intervention policy being evaluated, thus seriously biasing the causal effect estimation of the intended intervention. In addition, existing studies for such stochastic interventions have mainly focused on population-level effects \cite{diaz2013assessing,correa2020calculus, mcclean2024nonparametric}, leaving heterogeneous responses to such interventions less well discussed. Therefore, a principled framework is needed to define causal effects under incremental propensity score intervention, develop reliable causal effect estimators tailored to such soft interventions, and characterize heterogeneous treatment effects at the individual or subgroup level.

In this paper, we develop a unified causal inference framework for evaluating soft policy changes through incremental propensity score interventions. We formalize two estimands: Stochastic Average Treatment Effect (SATE), which quantifies the population-level change in expected outcomes
induced by an incremental policy, and the Stochastic Conditional Average Treatment Effect (SCATE), which characterizes how this change varies across covariate profiles. 

To estimate the population-level effects, we derive an efficient influence function (EIF) accounting for SATE and develop EIF-based estimators. When the propensity score is known, we show that the proposed estimator is unbiased even when the nuisance outcome regression model is misspecified. When the propensity score is unknown, since the propensity score directly determines the incremental intervention policy itself \cite{kennedy2019nonparametric, choi2026estimating}, inaccurate nuisance estimation can substantially affect the target effects. To mitigate this issue, we propose a decomposition-based representation learning framework for nuisance estimation under unknown propensity score: instead of treating all covariates as a homogeneous input, the proposed framework learns separate latent representations corresponding to treatment-predictive, outcome-predictive, and confounding variables. The propensity score and the outcome nuisance functions are then estimated using the representations aligned with their respective causal roles, reducing the influence of irrelevant covariates on nuisance estimation for more reliable downstream estimation of stochastic treatment effects. We further extend the framework from SATE to heterogeneous stochastic effect SCATE. Building on the efficient influence function, we construct a pseudo outcome whose conditional expectation equals SCATE. This allows us to estimate the SCATE through a cross-fitted regression in the spirit of doubly robust learners \cite{kennedy2023towards} for heterogeneous causal effects.

Our contributions are threefold. First, we formulate SATE and SCATE as unified population-level and covariate-conditional contrasts between an incremental intervention and the observational policy. Second, we develop an EIF-based estimation pipeline comprising a residual-corrected SATE estimator and a cross-fitted pseudo-outcome regression strategy for SCATE. Third, we introduce a role-specific representation-learning framework for nuisance estimation when the propensity score is unknown.

\section{Preliminaries}
\subsection{Incremental Propensity Score Intervention}
We consider an observational setting with covariates $\boldsymbol{X}$, binary treatment assignment $A \in \{0,1\}$, and outcome $Y$. Let
$\pi(\boldsymbol{x})=\mathbb{P}(A=1\mid \boldsymbol{X}=\boldsymbol{x})$
denote the propensity score under the observational treatment assignment mechanism. An incremental propensity score intervention defines a stochastic policy that perturbs the odds of treatment by a multiplicative factor $\delta>0$. Specifically, the resulted treatment probability under parameter $\delta$ is given by
\begin{equation}
q_{\delta}(\boldsymbol{x}) = \frac{\delta\pi(\boldsymbol{x})}{\delta\pi(\boldsymbol{x})+1-\pi(\boldsymbol{x})},
\label{incremental_score}
\end{equation}
where the parameter $\delta$ controls the strength and direction of the intervention: $\delta>1$ increases the odds of treatment, $\delta<1$ decreases them, and $\delta=1$ recovers the observational policy.


\subsection{Stochastic Treatment Effect under Incremental Propensity Score Intervention}
Given an intervention policy $e:\mathcal{X}\to[0,1]$, we define the conditional mean outcome under policy $e$ as
\begin{equation}
    \psi(\boldsymbol{x},e)
    =
    e(\boldsymbol{x}) \mu(\boldsymbol{x},1)
    +
    (1-e(\boldsymbol{x}))\mu(\boldsymbol{x},0),
    \label{eq:policy_value_conditional}
\end{equation}
where $\mu(\boldsymbol{x},a)=\mathbb{E}[Y\mid \boldsymbol{X}=\boldsymbol{x}, A=a]$ denotes the outcome model under treatment $a\in\{0,1\}$. This quantity represents the expected outcome for units with covariates $\boldsymbol{x}$ when treatment is assigned according to the intervention policy $e$.

Let $\pi(\cdot)$ denote the observational treatment policy and $q_\delta(\cdot)$ the incremental propensity score intervention defined in Eq.~\eqref{incremental_score}. We define the \textbf{Stochastic Average Treatment Effect (SATE)} of the incremental propensity score intervention $q_\delta$ relative to the observational policy $\pi$ as
\begin{equation}
    \tau_{\mathrm{SATE}}
    =
    \mathbb{E}_{\boldsymbol{X}}
    \left[
    \psi(\boldsymbol{X},q_\delta)
    -
    \psi(\boldsymbol{X},\pi)
    \right].
    \label{eq:sate_define}
\end{equation}
The SATE quantifies the population-level change in expected outcomes induced by shifting the observational treatment policy according to the incremental intervention.

To characterize heterogeneous responses to the same intervention, we further define the \textbf{Stochastic Conditional Average Treatment Effect (SCATE)} as
\begin{equation}
    \tau_{\mathrm{SCATE}}(\boldsymbol{x})
    =
    \psi(\boldsymbol{x},q_\delta)
    -
    \psi(\boldsymbol{x},\pi).
    \label{eq:scate_define}
\end{equation}
Substituting Eq.~\eqref{eq:policy_value_conditional} into
Eq.~\eqref{eq:scate_define} gives
\begin{equation}
\begin{aligned}
    \tau_{\mathrm{SCATE}}(\boldsymbol{x})
    &=
    \left[
    q_\delta(\boldsymbol{x})-\pi(\boldsymbol{x})
    \right]\cdot
    \left[
    \mu(\boldsymbol{x},1)-\mu(\boldsymbol{x},0)
    \right].
\end{aligned}
\label{eq:scate_decomposition}
\end{equation}
The first factor measures the extent to which the intervention changes the treatment probability for units with covariates $\boldsymbol{x}$, whereas the second is the conditional treatment contrast and indicates whether treatment improves the expected outcome for that covariate profile. Thus, SCATE quantifies the policy-induced change in expected outcomes while also, together with the direction of the intervention, indicating whether treatment is beneficial or harmful for units with a given covariate profile. In particular, for an intervention that increases treatment odds ($\delta>1$), a positive SCATE indicates an expected treatment benefit, whereas a negative SCATE indicates potential harm.




\section{Estimator for SATE}

Based on the definition of SATE in the previous section, we first propose an efficient influence function-based theorem for the target estimand SATE:

\begin{theorem}
\label{thm:eif_sate}
The uncentered efficient influence function  under known propensity score for
$\tau_{\mathrm{SATE}}
=
\mathbb{E}_{\boldsymbol{X}}
[
\psi(\boldsymbol{X},q_{\delta})
-
\psi(\boldsymbol{X},\pi)
]$
is given by
\begin{equation}
    \mathrm{EIF}_{\tau}(Z)
    =
    (
    q_{\delta}(\boldsymbol{X})-\pi(\boldsymbol{X})
    )
    \cdot
    (m(\boldsymbol{X},1)-m(\boldsymbol{X},0)
    ),
    \label{eq:eif_sate}
\end{equation}
where $Z=(\boldsymbol{X},A,Y)$ and $m(\boldsymbol{X},a)$ is defined as
\begin{equation}
m(\boldsymbol{X},a)
=
\frac{\mathbb{I}(A=a)}{\pi(a\mid \boldsymbol{X})}
(
Y-\mu(\boldsymbol{X},a)
)
+
\mu(\boldsymbol{X},a),
\label{eq:m_function}
\end{equation}
where $\mathbb{I}(\cdot)$ is the indicator function, and $m(\boldsymbol{X},a)$ satisfies
$\mathbb{E}[m(\boldsymbol{X},a)\mid \boldsymbol{X}=\boldsymbol{x}]
=
\mu(\boldsymbol{x},a)$.
\end{theorem}

\begin{proof}
Recall that the target estimand can be written as
\[
\begin{aligned}
\tau_{\mathrm{SATE}}
&=
\mathbb{E}_{\boldsymbol{X}}
\left[
\psi(\boldsymbol{X},q_{\delta})
-
\psi(\boldsymbol{X},\pi)
\right] \\
&=
\mathbb{E}_{\boldsymbol{X}}
\left[
\left(
q_{\delta}(\boldsymbol{X})-\pi(\boldsymbol{X})
\right)\cdot
\left(
\mu(\boldsymbol{X},1)-\mu(\boldsymbol{X},0)
\right)
\right].
\end{aligned}
\]
Let
$h(\boldsymbol{x})=q_{\delta}(\boldsymbol{x})-\pi(\boldsymbol{x})$, 
$\Delta\mu(\boldsymbol{x})=\mu(\boldsymbol{x},1)-\mu(\boldsymbol{x},0)$ and $\mathcal{Z}=(\boldsymbol{X},A,Y) \sim P$, then we have
\[
    \tau_{\mathrm{SATE}}(P)
    =
    \mathbb{E}
    \left[
    h(\boldsymbol{X})\Delta\mu(\boldsymbol{X})
    \right]= \int
    h(\boldsymbol{x})\Delta\mu(\boldsymbol{x})
    dP_{\boldsymbol{X}}(\boldsymbol{x}),
    \label{SATE_DEF}
\]
which is a linear functional of $\Delta\mu(\cdot)$. By construction, $m(\boldsymbol{X},a)$ is an uncentered influence-function representation for $\mu(\boldsymbol{X},a)$ since
$
    \mathbb{E}
    \left[
    m(\boldsymbol{X},a)
    \mid
    \boldsymbol{X}=\boldsymbol{x}
    \right]
    =
    \mu(\boldsymbol{x},a).$
Therefore, an uncentered influence function for
$\Delta\mu(\boldsymbol{X})$ is
$
    b(\mathcal{Z})
    =
    m(\boldsymbol{X},1)-m(\boldsymbol{X},0),
$
as the following equality holds:
\begin{equation}
\begin{aligned}
&\mathbb{E}
\left[
b(\mathcal{Z})
\mid
\boldsymbol{X}=\boldsymbol{x}
\right]\\
&=
\mathbb{E}
\left[
m(\boldsymbol{X},1)
\mid
\boldsymbol{X}=\boldsymbol{x}
\right]
-
\mathbb{E}
\left[
m(\boldsymbol{X},0)
\mid
\boldsymbol{X}=\boldsymbol{x}
\right] \\
&=
\mu(\boldsymbol{x},1)-\mu(\boldsymbol{x},0)
=
\Delta\mu(\boldsymbol{x}).
\end{aligned}
\end{equation}


By the standard linearity properties of influence functions \cite{laan2003unified,van2000asymptotic}, we have:

\begin{lemma}
\label{lem:linear_eif}
\textbf{Linearity of the EIF for Linear Functionals.}
If a point-wise parameter $g(\boldsymbol{X})$ admits an uncentered efficient influence function $B(\mathcal{Z})$ satisfying
$\mathbb{E}[B(\mathcal{Z})\mid \boldsymbol{X}]=g(\boldsymbol{X})$,
then the uncentered efficicent influence function of
$\theta(P)=\int h(\boldsymbol{x})g(\boldsymbol{x})dP_{\boldsymbol{X}}(\boldsymbol{x})$
is given by $U(\mathcal{Z})=h(\boldsymbol{X})B(\mathcal{Z}).$
\end{lemma}

In our setting, we have
$g(\boldsymbol{X})=\Delta\mu(\boldsymbol{X})$,
$B(\mathcal{Z})=b(\mathcal{Z})=m(\boldsymbol{X},1)-m(\boldsymbol{X},0)$, and
$h(\boldsymbol{X})=q_{\delta}(\boldsymbol{X})-\pi(\boldsymbol{X})$.
Applying Lemma~\ref{lem:linear_eif}, we obtain the EIF of $\tau_{\mathrm{SATE}}$:
\begin{equation}
\begin{aligned}
    &\mathrm{EIF}_{\tau}(\mathcal{Z})=h(\boldsymbol{X})b(\mathcal{Z})\\
    &=
    (
    q_{\delta}(\boldsymbol{X})-\pi(\boldsymbol{X})
    )\cdot
    (
    m(\boldsymbol{X},1)-m(\boldsymbol{X},0)).
    \end{aligned}
\end{equation}

It remains to verify that the expectation of this uncentered EIF equals the target estimand:
\begin{equation}
\begin{aligned}
&\mathbb{E}
\left[
\mathrm{EIF}_{\tau}(\mathcal{Z})
\right]\\
&=
\mathbb{E}_{\boldsymbol{X}}
\left[
\left(
q_{\delta}(\boldsymbol{X})-\pi(\boldsymbol{X})
\right)\cdot
\mathbb{E}
\left[
m(\boldsymbol{X},1)-m(\boldsymbol{X},0)
\mid
\boldsymbol{X}
\right]
\right] \\
&=
\mathbb{E}_{\boldsymbol{X}}
\left[
\left(
q_{\delta}(\boldsymbol{X})-\pi(\boldsymbol{X})
\right)\cdot
\left(
\mu(\boldsymbol{X},1)-\mu(\boldsymbol{X},0)
\right)
\right] \\
&=
\tau_{\mathrm{SATE}}.
\end{aligned}
\end{equation}
This completes the proof.
\end{proof}

\subsection{Estimator with Known Propensity Score}
We first consider the setting in which the observational propensity score $\pi(\boldsymbol{x})$ is known.
Let $\hat{\pi}(\boldsymbol{x})$, $\hat{\mu}(\boldsymbol{x},1)$ and $\hat{\mu}(\boldsymbol{x},0)$ denote the estimated nuisance functions of $\pi(\boldsymbol{x})$,
$\mu(\boldsymbol{x},1)$ and $\mu(\boldsymbol{x},0)$, respectively. Based on Theorem~\ref{thm:eif_sate}, we
construct the following residual-corrected estimator for SATE:
\begin{equation}
\begin{aligned}
        \hat{\tau}_{\mathrm{SATE}\text{-}\mathrm{R}}
    =
    \mathbb{P}_n
    [
    &\left(
    \hat{q}_{\delta}(\boldsymbol{X})-\hat{\pi}(\boldsymbol{X})
    \right)
    \cdot
    \left(
    \hat{\mu}(\boldsymbol{X},1)-\hat{\mu}(\boldsymbol{X},0)
    \right)
    \\
    &+\xi_1-\xi_0],
    \label{eq:estimator_sate}
    \end{aligned}
\end{equation}
where $\mathbb{P}_n[\cdot]$ denotes the empirical
average, the residual correction terms $\xi_1$ and $\xi_0$ are
defined as follows:
\begin{equation}
\begin{aligned}
\xi_1
&=
\frac{\mathbb{I}(A=1)}{\hat{\pi}(\boldsymbol{X})}
\left(
Y-\hat{\mu}(\boldsymbol{X},1)
\right)\cdot
\left(
\hat{q}_{\delta}(\boldsymbol{X})-\hat{\pi}(\boldsymbol{X})
\right),
\\
\xi_0
&=
\frac{\mathbb{I}(A=0)}{1-\hat{\pi}(\boldsymbol{X})}
\left(
Y-\hat{\mu}(\boldsymbol{X},0)
\right)\cdot
\left(
\hat{q}_{\delta}(\boldsymbol{X})-\hat{\pi}(\boldsymbol{X})
\right).
\end{aligned}
\label{eq:xi_terms_known_ps}
\end{equation}
The first term in Eq.~\eqref{eq:estimator_sate} is the plug-in estimator of SATE, while $\xi_1-\xi_0$ corrects the bias induced by errors in the estimated outcome nuisance function. Formally, we have the following theorem for the unbiasedness of the estimator:
\begin{theorem}
\label{thm:unbiased_known_ps}
\textbf{Unbiasedness with known propensity score.}
If the observational propensity score $\pi(\boldsymbol{x})$ is known and the
positivity $0<\pi(\boldsymbol{x})<1$ holds, then the estimator
$\hat{\tau}_{\mathrm{SATE}\text{-}\mathrm{R}}$ in
Eq.~\eqref{eq:estimator_sate} is unbiased for
$\tau_{\mathrm{SATE}}$.
\end{theorem}

\begin{proof}
Since the propensity score is known, we have
$\hat{\pi}(\boldsymbol{x})=\pi(\boldsymbol{x})$, and consequently the incremental
intervention policy is also known, i.e.,
$\hat{q}_{\delta}(\boldsymbol{x})=q_{\delta}(\boldsymbol{x})$. We allow the estimated outcome nuisance function $\hat{\mu}(\boldsymbol{x},a) \neq \mu(\boldsymbol{x},a)$ and we have the following error terms $\Delta_1$ and $\Delta_0$ satisfying:
\begin{equation}
\begin{aligned}
    \hat{\mu}(\boldsymbol{x},1)
=
\mu(\boldsymbol{x},1)+\Delta_1(\boldsymbol{x}),
\\
\hat{\mu}(\boldsymbol{x},0)
=
\mu(\boldsymbol{x},0)+\Delta_0(\boldsymbol{x}),
\label{eq:def_error_known_ps}
\end{aligned}
\end{equation}
where $\Delta_1(\boldsymbol{x})$ and $\Delta_0(\boldsymbol{x})$ denote the estimation errors of the outcome regressions.

Considering the population expectation of estimator $\hat{\tau}_{\mathrm{SATE}\text{-}\mathrm{R}}$ and Substituting
Eq.~\eqref{eq:def_error_known_ps} into Eq.~\eqref{eq:estimator_sate}, we obtain
\begin{equation}
\begin{aligned}
\hat{\tau}_{\mathrm{SATE}\text{-}\mathrm{R}}
    & = \mathbb{E}[(q_{\delta}(\boldsymbol{X})-\pi(\boldsymbol{X}))\cdot (\mu(\boldsymbol{X},1)-\mu(\boldsymbol{X},0))]\\
    & + \mathbb{E}[(q_{\delta}(\boldsymbol{X})-\pi(\boldsymbol{X}))\cdot (\Delta_1-\Delta_0)] + \mathbb{E}[\xi_1-\xi_0],
\end{aligned}
\label{eq:known_ps_bias_decomposition}
\end{equation}
Then according to the definition of $\tau_{SATE}$, we have 
\begin{equation}
\begin{aligned}
\hat{\tau}_{\mathrm{SATE}\text{-}\mathrm{R}}=\tau_{\mathrm{SATE}} + \mathbb{E}[(q_{\delta}(\boldsymbol{X})&-\pi(\boldsymbol{X})) \cdot (\Delta_1-\Delta_0)]\\ &+ \mathbb{E}[\xi_1-\xi_0]. 
\label{sater}
\end{aligned}
\end{equation}
Thus, it remains to show that the residual correction term cancels the bias induced by the outcome regression errors. Using the definitions of $\xi_1$ and $\xi_0$, we can write
\begin{equation}
\begin{aligned}
&\mathbb{E}[\xi_1-\xi_0]\\
& = \mathbb{E}[({q}_{\delta}(\boldsymbol{X})-{\pi}(\boldsymbol{X}))\cdot\mathbb{E}[Y-\hat{\mu}(\boldsymbol{X},1)|\boldsymbol{X},A=1] \\
&\qquad- ({q}_{\delta}(\boldsymbol{X})-{\pi}(\boldsymbol{X}))\cdot\mathbb{E}[Y-\hat{\mu}(\boldsymbol{X},0)|\boldsymbol{X},A=0]],
\end{aligned}
\label{eq_xi_derivation}
\end{equation}

The detailed derivation of Eq.~(\ref{eq:known_ps_bias_decomposition}) and (\ref{eq_xi_derivation}) can be found in Appendix. Then by the consistency assumption \cite{cole2009consistency}, potential outcome model
$\mu(\boldsymbol{x},a)=\mathbb{E}[Y\mid \boldsymbol{X}=\boldsymbol{x},A=a]$, and the definition error terms $\Delta_1$, $\Delta_0$,
we continue to write:
\begin{equation}
\begin{aligned}
&\mathbb{E}[\xi_1-\xi_0]\\
  &=\mathbb{E}[({q}_{\delta}(\boldsymbol{X})-{\pi}(\boldsymbol{X}))\cdot(\mu(\boldsymbol{X},1)-\hat{\mu}(\boldsymbol{X},1))\\
  &\quad -({q}_{\delta}(\boldsymbol{X})-{\pi}(\boldsymbol{X}))\cdot(\mu(\boldsymbol{X},0)-\hat{\mu}(\boldsymbol{X},0))]\\
  &= \mathbb{E}[-({q}_{\delta}(\boldsymbol{X})-{\pi}(\boldsymbol{X}))\cdot \Delta_1+({q}_{\delta}(\boldsymbol{X})-{\pi}(\boldsymbol{X}))\cdot \Delta_0]\\
  & = \mathbb{E}[({q}_{\delta}(\boldsymbol{X})-{\pi}(\boldsymbol{X}))\cdot(\Delta_0-\Delta_1)],
\end{aligned}
\label{eq:xi_cancels_bias}
\end{equation}
Combining Eq.~\eqref{sater} and
Eq.~\eqref{eq:xi_cancels_bias}, the two error terms cancel:
\begin{equation}
\begin{aligned}
 &\hat{\tau}_{\mathrm{SATE}\text{-}\mathrm{R}}\\
 &=\tau_{\mathrm{SATE}} + \mathbb{E}[(q_{\delta}(\boldsymbol{X})-\pi(\boldsymbol{X}))\cdot (\Delta_1-\Delta_0)] + \mathbb{E}[\xi_1-\xi_0]\\
         &=\tau_{\mathrm{SATE}}+\mathbb{E}[(q_{\delta}(\boldsymbol{X})-\pi(\boldsymbol{X}))\cdot (\Delta_1-\Delta_0)]\\
         &\quad+\mathbb{E}[({q}_{\delta}(\boldsymbol{X})-{\pi}(\boldsymbol{X}))\cdot(\Delta_0-\Delta_1)]\\
         &=\tau_{\mathrm{SATE}}.
\end{aligned}
\end{equation}
This completes the proof.
\end{proof}

\subsection{Estimator with Unknown Propensity Score}



We next consider the setting in which the observational propensity score $\pi(\boldsymbol{x})$ is unknown. This introduces a distinctive challenge because $\pi(\boldsymbol{x})$ appears both in the EIF residual correction and in the definition of the incremental policy. Consequently, estimation error in $\hat{\pi}(\boldsymbol{x})$ affects not only the final estimator but also the policy being evaluated, since $\hat q_\delta(\boldsymbol{x})\neq q_\delta(\boldsymbol{x})$ whenever
$\hat{\pi}(\boldsymbol{x})\neq\pi(\boldsymbol{x})$. The unbiasedness guarantee from the known propensity score setting therefore does not directly carry over, making accurate nuisance estimation particularly important.

A direct approach is to estimate both nuisance functions from the full covariate vector. However, treating all covariates as a homogeneous input may be suboptimal as covariates may play fundamentally different roles, ignoring these distinct causal roles can lead to inefficient or biased nuisance estimation. We therefore posit a role-specific decomposition into treatment-predictive variables $\boldsymbol{X}_a$, which affect  treatment $A$ but not outcome $Y$; outcome-predictive variables $\boldsymbol{X}_y$, which affect $Y$ but not $A$; and confounders $\boldsymbol{X}_c$, which affect both $A$ and $Y$. Under this structure, the nuisance functions satisfy
\begin{equation}
\begin{aligned}
    \pi(\boldsymbol{X})
    =
    \mathbb{P}(A=1\mid \boldsymbol{X}_a,\boldsymbol{X}_c),\\
    \mu(\boldsymbol{X},a)
    =
    \mathbb{E}[Y\mid \boldsymbol{X}_c,\boldsymbol{X}_y,A=a].
    \end{aligned}
\end{equation}

In practice, however, the partition
$\{\boldsymbol{X}_a,\boldsymbol{X}_c,\boldsymbol{X}_y\}$ is typically unknown.
We therefore introduce a decomposition-based framework that infers these latent components from the observed covariates. The model learns three representations corresponding to treatment-predictive, outcome-predictive, and confounding information, and then uses them to estimate the propensity score and outcome regression.

\paragraph{Shared encoder.}
The observed covariates $\boldsymbol{X}$ are first mapped into a shared latent representation:
\begin{equation}
    \boldsymbol{Z}=f_s(\boldsymbol{X}),
\end{equation}
where $f_s(\cdot)$ is parameterized by a multilayer perceptron (MLP). The shared encoder extracts high-level features from the observed covariates before they are specialized according to their roles in treatment assignment and outcome generation.

\paragraph{Task-specific encoders.}
We then employ three task-specific subnetworks to decompose the shared representation $\boldsymbol{Z}$ into treatment-predictive, confounding, and outcome-predictive representations:
\begin{equation}
    \boldsymbol{Z}_a=f_a(\boldsymbol{Z}),\qquad
    \boldsymbol{Z}_c=f_c(\boldsymbol{Z}),\qquad
    \boldsymbol{Z}_y=f_y(\boldsymbol{Z}),
\end{equation}
where $f_a(\cdot)$, $f_c(\cdot)$, and $f_y(\cdot)$ are implemented as multi-layer perceptrons. The learned representations are then trained through multi-task objectives that align each component with its intended causal role.

\paragraph{Treatment prediction.}
To learn the components relevant for treatment assignment, we jointly use the treatment-predictive representation $\boldsymbol{Z}_a$ and the confounding representation $\boldsymbol{Z}_c$ to predict the observed treatment $A$. Specifically, we parameterize a treatment head $g_a(\cdot)$ to estimate propensity score:
\begin{equation}
    \widehat{\pi}(\boldsymbol{X})
    =
    \widehat{\mathbb{P}}(A=1\mid \boldsymbol{X})
    =
    \sigma\left(
    g_a([\boldsymbol{Z}_a,\boldsymbol{Z}_c])
    \right),
\end{equation}
where $[\cdot,\cdot]$ denotes concatenation and $\sigma(\cdot)$ is the sigmoid function. The treatment prediction loss is given by the binary cross-entropy:
\begin{equation}
    \mathcal{L}_A
    =
    \mathbb{E}
    \left[
    -A\log \widehat{\pi}(\boldsymbol{X})
    -
    (1-A)\log\{1-\widehat{\pi}(\boldsymbol{X})\}
    \right].
\end{equation}
This objective encourages $\boldsymbol{Z}_a$ and $\boldsymbol{Z}_c$ to retain information predictive of treatment assignment, thereby supporting estimation of the observational propensity score.

\paragraph{Outcome prediction.} To estimate the outcome regression, we use the confounding representation $\boldsymbol{Z}_c$ together with the outcome-predictive representation $\boldsymbol{Z}_y$. We parameterize an outcome head $g_y(\cdot)$ and predict the outcome as
\begin{equation}
    \widehat{Y}
    =
    g_y([\boldsymbol{Z}_c,\boldsymbol{Z}_y,a]).
\end{equation}
The outcome head is trained by minimizing the MSE loss:
\begin{equation}
    \mathcal{L}_Y
    =
    \mathbb{E}
    \left[
    (Y-\widehat{Y})^2
    \right].
\end{equation}

\paragraph{Representation separation.}
The treatment and outcome prediction losses encourage the learned representations to contain information useful for their corresponding prediction tasks. However, without additional constraints, the three representations may still encode overlapping information. To encourage a more separated decomposition, we introduce a mutual information regularization term based on MINE \cite{belghazi2018mutual}:
\begin{equation}
    \mathcal{L}_{\mathrm{MI}}
    =
    \lambda_{ay}\widehat{I}(\boldsymbol{Z}_a;\boldsymbol{Z}_y)
    +
    \lambda_{ac}\widehat{I}(\boldsymbol{Z}_a;\boldsymbol{Z}_c)
    +
    \lambda_{cy}\widehat{I}(\boldsymbol{Z}_c;\boldsymbol{Z}_y),
\end{equation}
where $\widehat{I}(\cdot;\cdot)$ denotes the mutual information estimated by MINE, and $\lambda_{ay}$, $\lambda_{ac}$, and $\lambda_{cy}$ are nonnegative hyperparameters. Minimizing this regularizer discourages redundant information across the treatment-predictive, outcome-predictive, and confounding representations, thereby promoting a more structured decomposition.

\paragraph{Overall objective.}
The representation model is trained by jointly optimizing treatment prediction, outcome prediction, representation separation, and weight regularization:
\begin{equation}
    \mathcal{L}
    =
    \mathcal{L}_Y
    +
    \alpha \mathcal{L}_A
    +
    \beta \mathcal{L}_{\mathrm{MI}}
    +
    \gamma \|\Theta\|_2^2,
\end{equation}
where $\Theta$ denotes all trainable parameters, and
$\alpha$, $\beta$, and $\gamma$ are nonnegative hyperparameters controlling the relative contribution of each term. After training, the treatment head provides the estimated propensity score $\hat{\pi} (\boldsymbol{x})$, while the outcome head provides the estimated outcome regressions $\hat{\mu} (\boldsymbol{x},1)$ and $\hat{\mu}(\boldsymbol{x},0)$.

Given the estimated propensity score, we construct the corresponding incremental intervention policy
$\hat{q}_\delta(\boldsymbol{x})$. We then plug $\hat{\pi}(\boldsymbol{x})$, $\hat{q}_\delta(\boldsymbol{x})$,
$\hat{\mu}(\boldsymbol{x},1)$, and $\hat{\mu}(\boldsymbol{x},0)$ into the EIF-based estimator in Eq.~\eqref{eq:estimator_sate} to obtain the SATE estimate under unknown propensity scores.

\section{Estimator for SCATE}
\label{subsec:scate_estimator}

We now extend the proposed framework from the population-level $\tau_{\mathrm{SATE}}$ to the heterogeneous stochastic effect $\tau_{\mathrm{SCATE}}(\boldsymbol{x})$. Recall the definition of SATE, SCATE:
\begin{equation}
    \begin{aligned}
\tau_{\mathrm{SCATE}}(\boldsymbol{x})
=
\psi(\boldsymbol{x},q_{\delta})
-
\psi(\boldsymbol{x},\pi),\\
\tau_{\mathrm{SATE}}
=
\mathbb{E}_{\boldsymbol{X}}
[
\tau_{\mathrm{SCATE}}(\boldsymbol{X})
],
    \end{aligned}
\end{equation}
and Theorem \ref{thm:eif_sate}, the key observation is that the EIF-based signal derived for SATE also induces a natural pseudo-outcome for SCATE. For a policy $e$, define
\[
\psi(\boldsymbol{x},e;m)
=
e(\boldsymbol{x})m(\boldsymbol{x},1)
+
(1-e(\boldsymbol{x}))m(\boldsymbol{x},0),
\]
$$
where \quad
m(\boldsymbol{X},a)
=
\frac{\mathbb{I}(A=a)}{\pi(a\mid \boldsymbol{X})}
\{Y-\mu(\boldsymbol{X},a)\}
+
\mu(\boldsymbol{X},a).
\label{eq:def_m_scate}
$$
Since
$\mathbb{E}[m(\boldsymbol{X},a)\mid \boldsymbol{X}=\boldsymbol{x}]
=
\mu(\boldsymbol{x},a)$,
we have
\begin{equation}
\begin{aligned}
\phi_{\mathrm{SCATE}}(Z)
=
\psi(\boldsymbol{X},q_\delta;&m)
-
\psi(\boldsymbol{X},\pi;m),
\\
\mathbb{E}
[
\phi_{\mathrm{SCATE}}(Z)
\mid
\boldsymbol{X}=\boldsymbol{x}
]
&=
\psi(\boldsymbol{x},q_\delta)
-
\psi(\boldsymbol{x},\pi)\\
&=
\tau_{\mathrm{SCATE}}(\boldsymbol{x}),
\end{aligned}
\label{eq:scate_oracle_signal}
\end{equation}
Thus, $\phi_{\mathrm{SCATE}}(Z)$ where $Z=(\boldsymbol{X},A,Y)$ is an oracle pseudo-outcome whose conditional
expectation equals the target SCATE. This motivates a regression-based estimator:
if the nuisance functions were known, one could estimate
$\tau_{\mathrm{SCATE}}(\boldsymbol{x})$ by regressing
$\phi_{\mathrm{SCATE}}$ on $\boldsymbol{X}$. This construction is
analogous to the DR-Learner \cite{kennedy2023towards}, in which an EIF-based pseudo-outcome for the ATE has a conditional expectation equal to the CATE.

\paragraph{Pseudo-outcome with estimated nuisances.}

In practice, the nuisance functions $\pi(\boldsymbol{x})$ and
$\mu(\boldsymbol{x},a)$ are usually unknown. We estimate them using the decomposition-based representation model described in the previous section. In particular, the treatment head yields
$\hat{\pi}(\boldsymbol{x})$, and the outcome head yields
$\hat{\mu}(\boldsymbol{x},a)$ for $a\in\{0,1\}$. The estimated incremental propensity score intervention policy $\hat{q}_{\delta}$ is obtained by the transformation in Eq.(\ref{incremental_score}), $\hat{m}(\boldsymbol{X},a)$ can be obtained by:
\begin{equation}
\hat m(\boldsymbol{X},a)
=
\frac{\mathbb{I}(A=a)}{\hat{\pi}(a\mid \boldsymbol{X})}
(Y-\hat{\mu}(\boldsymbol{X},a))
+
\hat{\mu}(\boldsymbol{X},a),
\label{eq:m_hat_scate}
\end{equation}

Given these estimated nuisance functions,  we can formulate the estimated SCATE pseudo-outcome as follows:
\begin{equation}
\begin{aligned}
\hat{\phi}_{\mathrm{SCATE}}(Z)
&=
\psi(\boldsymbol{X},\hat q_\delta;\hat m)
-
\psi(\boldsymbol{X},\hat\pi;\hat m)
\\
&=
(\hat q_\delta(\boldsymbol{X})-\hat\pi(\boldsymbol{X}))
(
\hat m(\boldsymbol{X},1)-\hat m(\boldsymbol{X},0)
).
\end{aligned}
\label{eq:phi_hat_scate}
\end{equation}

\paragraph{Cross-fitted regression for SCATE.}

Directly constructing the pseudo-outcome and fitting the SCATE regression on the same sample set may lead to overfitting. To reduce the dependence between the estimated nuisance functions and the second-stage pseudo-outcome regression, we adopt a cross-fitted procedure similar to that used in pseudo-outcome-based heterogeneous treatment effect estimation \cite{kennedy2023towards}.

Let $\mathcal{D}=\{(\boldsymbol{X}_i,A_i,Y_i)\}_{i=1}^{n}$
denote the observational sample. We randomly partition the sample indices into $K$ approximately equal-sized folds
$\mathcal{I}_1,\ldots,\mathcal{I}_K$.
For each fold $k$, let $\mathcal{I}_k^c=\{1,\ldots,n\}\setminus\mathcal{I}_k$
denote its complement. The cross-fitted SCATE estimator is constructed through the following steps.

\begin{enumerate}
    \item[\textbf{(1)}] \textbf{Nuisance estimation.}
    For each fold $k$, we use observations in $\mathcal{I}_k^c$ to fit the  propensity score and outcome regression models, yielding
    \[
    \hat{\pi}^{(-k)}(\boldsymbol{x})
    \quad\text{and}\quad
    \hat{\mu}^{(-k)}(\boldsymbol{x},a),
    \qquad a\in\{0,1\}.
    \]
    The corresponding incremental intervention policy is
    \begin{equation}
    \hat q_{\delta}^{(-k)}(\boldsymbol{x})
    =
    \frac{
    \delta\hat{\pi}^{(-k)}(\boldsymbol{x})
    }{
    \delta\hat{\pi}^{(-k)}(\boldsymbol{x})
    +1-\hat{\pi}^{(-k)}(\boldsymbol{x})
    }.
    \label{eq:q_hat_crossfit}
    \end{equation}

    \item[\textbf{(2)}] \textbf{Pseudo-outcome construction.}
    For each observation $i\in\mathcal{I}_k$, we construct
    \begin{equation}
    \begin{aligned}
    \hat m_i^{(-k)}(a)
    =
    \frac{\mathbb{I}(A_i=a)}
    {\hat{\pi}^{(-k)}(a\mid\boldsymbol{X}_i)}
    &\left(Y_i-\hat{\mu}^{(-k)}(\boldsymbol{X}_i,a)\right)\\
    &+
    \hat{\mu}^{(-k)}(\boldsymbol{X}_i,a),
    \label{eq:m_hat_crossfit}
        \end{aligned}
    \end{equation}
    and we can obtain the fold-specific pseudo-outcome as
    \begin{equation}
    \begin{aligned}
    \hat{\phi}_{\mathrm{SCATE},i}^{(-k)}
    =
    &\left(
    \hat q_{\delta}^{(-k)}(\boldsymbol{X}_i)
    -
    \hat{\pi}^{(-k)}(\boldsymbol{X}_i)
    \right)\\
    &\times
    \left(
    \hat m_i^{(-k)}(1)-\hat m_i^{(-k)}(0)
    \right).
    \end{aligned}
    \label{eq:phi_hat_crossfit}
    \end{equation}
\end{enumerate}

\begin{enumerate}
    \item[\textbf{(3)}] \textbf{Second-stage regression.}
    After constructing the pseudo-outcomes for all folds, we collect the cross-fitted sample
    \[
    \left\{
    \left(
    \boldsymbol{X}_i,
    \hat{\phi}_{\mathrm{SCATE},i}^{(-k(i))}
    \right)
    \right\}_{i=1}^{n},
    \]
where $k(i)$ denotes the fold containing observation $i$. We then estimate the SCATE function by regressing the cross-fitted pseudo-outcomes on the covariates:
    \begin{equation}
    \hat{\tau}_{\mathrm{SCATE}}
    \in
    \arg\min_{g\in\mathcal{G}}
    \frac{1}{n}
    \sum_{i=1}^{n}
    \left\{
    \hat{\phi}_{\mathrm{SCATE},i}^{(-k(i))}
    -
    g(\boldsymbol{X}_i)
    \right\}^{2},
    \label{eq:scate_regression}
    \end{equation}
    where $\mathcal{G}$ denotes a flexible function class, such as neural networks, random forests, etc. We adopt neural network as regressor in this work. The fitted regression function
    $\hat{\tau}_{\mathrm{SCATE}}(\boldsymbol{x})$ provides the estimated heterogeneous stochastic treatment effect for a covariate profile $\boldsymbol{x}$.
\end{enumerate}

\section{Experiment}

Our experiments are designed to answer three main questions. First, when the propensity score is known, can the proposed EIF-based estimator accurately recover the SATE across different covariate dimensions and incremental intervention strengths? Second, when the propensity score is unknown and must be estimated from observational data, how does the proposed decomposition-based estimator perform for the SATE estimation? Third, can the proposed pseudo-outcome regression estimator recover stochastic heterogeneous effects and accurately estimate the SCATE across covariate profiles?

\paragraph{Data Generation.} We generate a synthetic observational dataset containing $n=10{,}000$ samples
and $p=3d$ normally distributed covariates. The $p$ covariates are partitioned into $d$ confounders, $d$ treatment-predictive variables, and $d$ outcome-predictive variables. Treatment assignments are sampled from a nonlinear propensity score model, while the conditional mean outcomes under treatment and control are generated using separate nonlinear functions with additive Gaussian noise. Since the true propensity score and outcome functions are available by construction, we can obtain the ground-truth SCATE  and SATE under incremental propensity score interventions. The complete data-generating process and parameter specifications are provided in Appendix.

\paragraph{Configuration.} Unless otherwise specified, we set $\alpha=0.1,\beta=0.5$ and $\gamma=1e-4$. We consider two settings in the following evaluations.  First, we vary the covariate dimension as $d\in\{30,40,50,60,70\}$ while fixing the incremental intervention strength at $\delta=2$. Second, we vary the incremetal parameter $\delta\in\{1.5,2.0,2.5,3.0,3.5\}$ while fixing dimension $d=50$, and the  simulated data are randomly divided into training and test sets using a 70\%/30\% split. We report the mean absolute error $\epsilon_{\mathrm{MAE}}$ for SATE estimation and mean squared error $\epsilon_{\mathrm{MSE}}$ for SCATE estimation.



\begin{table}[t]
\centering
\caption{Performance Comparison between \textsc{Plug-in} and \textsc{EIF-based} Estimator for SATE in terms of $\epsilon_{\mathrm{MAE}}$, lower is better.}
\label{SATE_known}
\renewcommand{\arraystretch}{1.3}
\scalebox{0.92}{
\begin{tabular}{c|ccccc}
\hline
Model     & $d=30$          & 40              & 50              & 60              & 70              \\ \hline
\textsc{Plug-in}   & 0.0149          & 0.0902          & 0.0405          & 0.0151          & 0.0435          \\
\textsc{EIF-based} & \textbf{0.0083} & \textbf{0.0077} & \textbf{0.0106} & \textbf{0.0076} & \textbf{0.0026} \\ \hline
Model     & $\delta=1.5$    & 2.0             & 2.5             & 3.0             & 3.5             \\ \hline
\textsc{Plug-in}  & 0.0241          & 0.0405          & 0.0527          & 0.0621          & 0.0696          \\
\textsc{EIF-based} & \textbf{0.0066} & \textbf{0.0106} & \textbf{0.0132} & \textbf{0.0151} & \textbf{0.0165} \\ \hline
\end{tabular}
}
\end{table}

\subsection{SATE Estimation with Known Propensity Score}
We first evaluate SATE estimation in the setting where the observational propensity score $\pi(\boldsymbol{x})$ is known. We compare the proposed \textsc{EIF-based} estimator with the \textsc{Plug-in} estimator, which directly substitutes the known propensity score and estimated outcome regressions into the definition of SATE to estimate SATE. For a fair comparison, both estimators use the same neural network, training procedure, and hyperparameters to estimate the outcome regressions $\hat{\mu}(\boldsymbol{x},0)$ and $\hat{\mu}(\boldsymbol{x},1)$.

As shown in Table~\ref{SATE_known}, the proposed \textsc{EIF-based} estimator achieves lower SATE estimation error than the \textsc{Plug-in} estimator across all considered covariate dimensions and intervention strengths. The \textsc{EIF-based} estimator exhibits greater stability as the covariate dimension increases and consistently outperforms the \textsc{Plug-in} estimator for different values of $\delta$. Because the two methods share the same outcome regression model, this improvement demonstrates the benefit of the EIF residual correction.

\subsection{SATE Estimation with Unknown Propensity Score}
We next evaluate the decomposition-based SATE estimator introduced previously, which learns role-specific representations
for propensity score and outcome regression estimation. 

Specifically, we compare the proposed estimator, denoted by \textsc{Decomp-EIF}, with two groups of baselines: First, \textsc{Decomp-Plugin} uses exactly the same decomposition architecture and estimated nuisance functions as \textsc{Decomp-EIF}, but directly substitutes $\hat{\pi}$, $\hat q_\delta$, and $\hat{\mu}$ into the definition of SATE without applying the EIF residual correction. This comparison isolates the contribution of the EIF-based estimation strategy. Second, we consider a family of EIF-based estimators without proposed
decomposition, estimating the nuisance functions directly from the original covariates and employing OLS (linear regression),Dragonnet \cite{shi2019adapting}, CFR and TARNet \cite{shalit2017estimating} as the outcome model. These baselines are to evaluate the contribution of role-specific decomposition while retaining the same EIF-based SATE estimation strategy. For fair comparison, we estimate the propensity score $\hat{\pi}(\boldsymbol{x})$ using the same MLP network structure for those non-decomposition baselines without propensity score head.

\begin{figure}[t]
\centering
\hspace*{-4mm}
\subfigure[Covariate Dimension]{
\begin{minipage}{0.5\linewidth}
\centering
\includegraphics[width=1.7in]{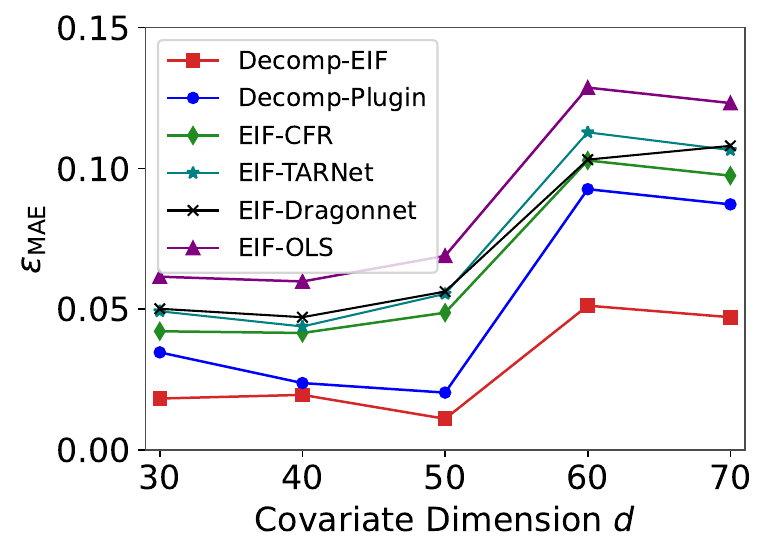}
\end{minipage}%
}%
\subfigure[Incremental Strength]{
\begin{minipage}{0.5\linewidth}
\centering
\includegraphics[width=1.7in]{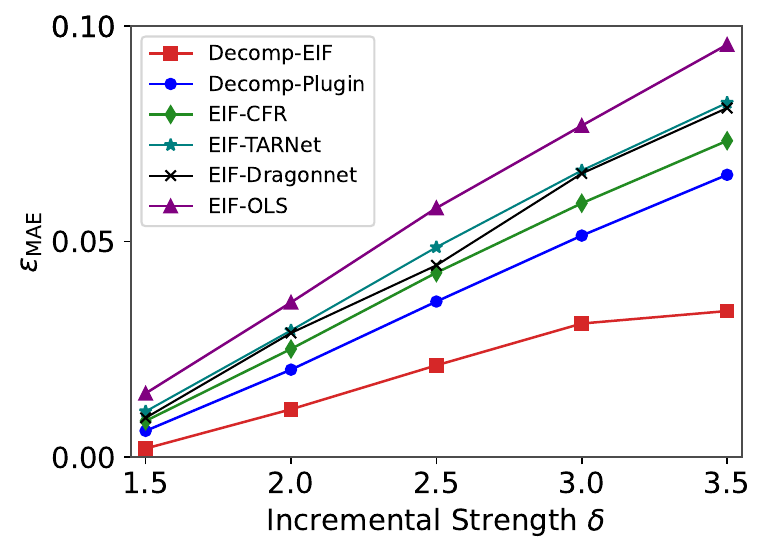}
\end{minipage}%
}%
\centering
\vspace{-2mm}
\caption{SATE Estimation with Unknown Propensity Score.}
\vspace{-4mm}
\label{fig:sate_unknown_propensity}
\end{figure}

As shown in Figure~\ref{fig:sate_unknown_propensity}, \textsc{Decomp-EIF} achieves the lowest SATE estimation error in both different component dimension and incremental strength settings. Its improvement over \textsc{Decomp-Plugin} demonstrates the benefit of incorporating the EIF residual correction after estimating the nuisance functions. Although both they use the same decomposition architecture and nuisance models, the plug-in estimator directly propagates nuisance estimation errors into the estimated SATE, whereas the EIF-based estimator uses observed outcome residuals to reduce their influence. 
\textsc{Decomp-EIF} also consistently outperforms the non-decomposition baselines, which estimate the propensity score and outcome regressions from the full covariate vector, including variables irrelevant to the corresponding prediction task. In contrast, \textsc{Decomp-EIF} learns separate treatment-predictive, outcome-predictive, and confounding representations for more accurate nuisance estimation. These results suggest
that combining role-specific nuisance estimation with EIF residual correction produces more reliable SATE estimates.

\subsection{SCATE Estimation}
In this section, we evaluate the performance of the proposed SCATE estimator. We follow the experimental setup used in the preceding experiments, including the covariate dimensionality and incremental intervention strength.

We denote the proposed cross-fitted EIF-based SCATE estimator by
\textsc{CF-EIF}, and compare the proposed estimator with following variants: (1) \textsc{Direct-EIF} constructs the estimated EIF pseudo-outcome in Eq.~(\ref{eq:phi_hat_scate}) using the fitted propensity score and outcome models, and directly treats the resulting pseudo-outcome as the SCATE estimate without regression; (2) \textsc{Direct-PI} directly estimates SCATE by substituting the fitted propensity score and outcome models into the definition of SCATE, which does not use either the EIF correction or pseudo-outcome regression; (3) \textsc{PI-Reg} replaces the EIF pseudo-outcome in the
regression procedure with the plug-in outcome based on the definition of SCATE.

\begin{figure}[t]
\centering
\hspace*{-4mm}
\subfigure[Covariate Dimension]{
\begin{minipage}{0.5\linewidth}
\centering
\includegraphics[width=1.7in]{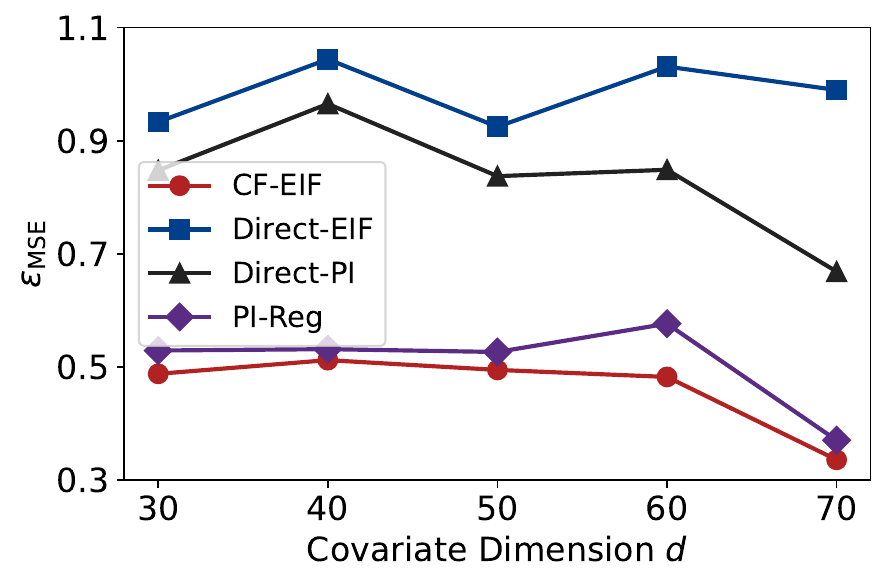}
\end{minipage}%
}%
\subfigure[Incremental Strength]{
\begin{minipage}{0.5\linewidth}
\centering
\includegraphics[width=1.7in]{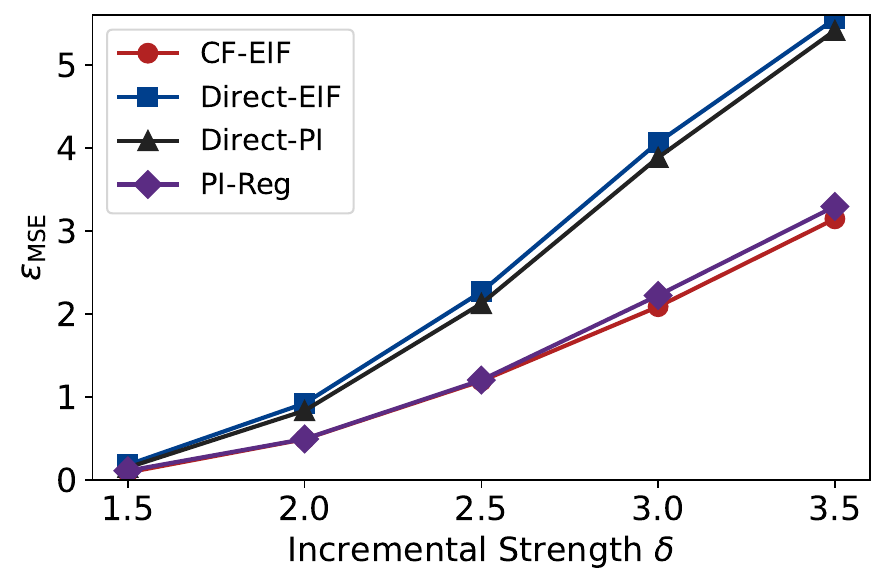}
\end{minipage}%
}%
\centering
\vspace{-2mm}
\caption{SCATE Estimation Comparison.}
\vspace{-4mm}
\label{fig:scate_results}
\end{figure}

As shown in Figure~\ref{fig:scate_results}, \textsc{CF-EIF} consistently achieves the best SCATE estimation accuracy across different covariate dimensions and incremental strengths. Although \textsc{PI-Reg} is the strongest baseline, \textsc{CF-EIF} generally performs better than \textsc{PI-Reg}, indicating that the EIF-based pseudo-outcome provides additional residual correction beyond the benefit of regression alone. The substantially larger errors of the two direct estimators, \textsc{Direct-EIF} and \textsc{Direct-PI}, further demonstrate the importance of the second-stage regression for recovering heterogeneous stochastic effects. In particular, \textsc{Direct-EIF} performs even worse than \textsc{Direct-PI}.This result does not diminish the value of the EIF construction: the raw pseudo-outcome is a high-variance signal rather than a direct unit-level estimate of SCATE, and only its conditional expectation given $\boldsymbol{X}$ equals the target effect. Regression is therefore necessary to recover this conditional expectation and reduce the variance of the EIF signal.

\subsection{Case Study on Real-World Data}
We further conduct a case study on the real-world dataset Jobs
\cite{lalonde1986evaluating,smith2005does,shalit2017estimating}. The binary treatment $A=1$ indicates participation in a job-training program, and the binary outcome $Y=1$ indicates employment status after training. Because individual counterfactual outcomes are unavailable, the estimation errors of SATE and SCATE cannot be directly evaluated. Nevertheless, the randomized component in this project provides an experimental ATE $=0.0779>0$, indicating that job training improves employment on average. Thus, a positive ATE provides a natural directional sanity check in this application: if the beneficial effects of job training are broadly distributed, increasing the treatment odds ($\delta>1$) should produce a positive SATE, whereas decreasing the odds
($\delta<1$) should produce a negative SATE. We evaluate this pattern on three predefined train--test splits and compare the proposed EIF-based estimator with the plug-in estimator.

\begin{figure}[t]
    \centering
    \includegraphics[width=\linewidth]{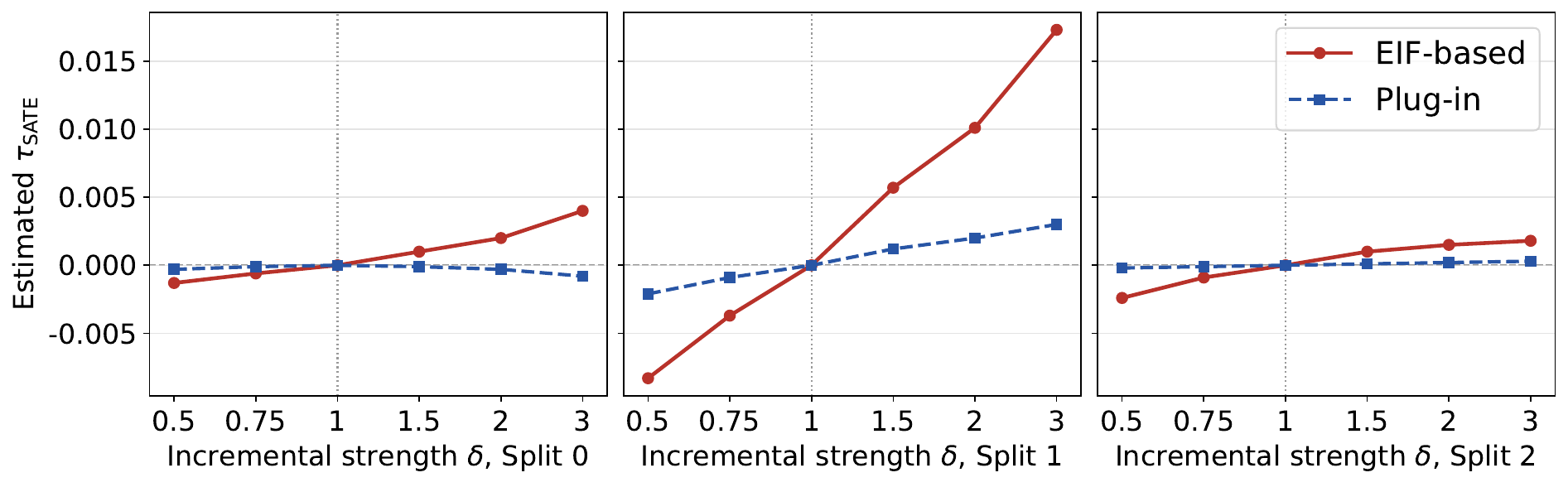}
    \caption{SATE estimates under different incremental intervention strengths
    on three Jobs data splits.}
    \label{fig:jobs_sate}
\end{figure}

As shown in Fig.~\ref{fig:jobs_sate}, the proposed EIF-based estimator exhibits the expected directional pattern consistently across all three splits. Its SATE estimates are negative when $\delta<1$, equal to zero at $\delta=1$ by construction, and positive when $\delta>1$. Moreover, the estimated effect magnitude generally increases as the intervention moves further from the observational policy. In contrast, the plug-in estimator produces substantially smaller estimates and fails the directional check in Split~0, where it yields negative SATE estimates even when $\delta>1$. These results suggest that the
EIF residual correction reduces sensitivity to outcome-model error and provides more stable, policy-consistent SATE estimates across data splits. 

We also conduct a case study on the Jobs dataset to assess whether SCATE estimation can translate into effective treatment decisions. Speficically, since individual counterfactual outcomes are unavailable, we use the SCATE estimates from the proposed EIF-based estimator and the plug-in baseline to construct individualized treatment policies and evaluate them using Policy Risk across multiple settings. The results show that the proposed estimator achieves a lower Policy Risk than the plug-in one, indicating the utility of the proposed SCATE estimator in inducing an effective treatment policy for higher employment rate. Due to the page limit, complete results and details are provided in the Appendix.


\section{Related Work}

Stochastic interventions replace the observational treatment mechanism with a user-specified probability distribution. Early work formalized population intervention effects under stochastic policies and developed IPTW, augmented IPTW, and targeted maximum likelihood estimators \cite{munoz2012population}. Related approaches include modified treatment policies that shift the treatment actually received \cite{haneuse2013estimation} and interventions that depend on the natural treatment value \cite{young2014identification}. For the incremental propensity score intervention, \cite{kennedy2019nonparametric} gives identifying conditions for the corresponding effects and proposes efficient nonparametric estimators. Subsequent work has studied practical applications to time-fixed exposures \cite{naimi2021incremental}, longitudinal settings with
dropout and many treatment occasions \cite{kim2021incremental}, and treatment policies subject to resource constraints \cite{sarvet2023longitudinal}. A broader overview of their identification, estimation, and efficiency properties
is provided by \citet{bonvini2023incremental}. More detailed literature review can be found in Appendix.

\section{Conclusion}
In this work, we develop a unified framework for estimating average and heterogeneous causal effects under incremental propensity score interventions. We formulate SATE and SCATE as policy-relevant estimands and derive an EIF-based SATE estimator that augments plug-in estimation with outcome residual correction. For the unknown-propensity setting, we introduce a
decomposition-based framework that learns role-specific representations for more reliable nuisance estimation. We further propose a cross-fitted EIF pseudo-outcome regression estimator for SCATE, combining residual correction with conditional regression to recover heterogeneous stochastic
effects. Extensive empirical results demonstrate the complementary benefits of these components and the improved estimation accuracy of the proposed framework.

\bibliography{aaai2027}

 \appendix
\clearpage
\newpage
\setcounter{secnumdepth}{2}
\twocolumn[
\begin{center}
    {\LARGE\bfseries Appendix}
\end{center}
\vspace{1em}
]
\refstepcounter{section}

\setcounter{subsection}{0}
\subsection{Assumptions}
\label{app:identification_assumptions}

Let $Y(a)$ denote the potential outcome under treatment level
$a\in\{0,1\}$, and let
$\pi(\boldsymbol{x})=\mathbb{P}(A=1\mid\boldsymbol{X}=\boldsymbol{x})$.
Following standard causal inference theory
\cite{rubin1974estimating,rosenbaum1983central,cole2009consistency},
we impose the following assumptions to link the counterfactual estimands to the observed data distribution.

\begin{assumption}[Consistency]
\label{assump:consistency}
For each $a\in\{0,1\}$, if an individual receives treatment $A=a$, then the
observed outcome equals the corresponding potential outcome:
\begin{equation}
A=a
\quad\Longrightarrow\quad
Y=Y(a).
\end{equation}
Equivalently,
\begin{equation}
Y=AY(1)+(1-A)Y(0).
\end{equation}
This assumption requires the treatment to be well defined and excludes
different unmodeled versions of the same treatment.
\end{assumption}

\begin{assumption}[Ignorability]
\label{assump:exchangeability}
Conditional on the observed covariates $\boldsymbol{X}$, treatment assignment
is independent of the potential outcomes:
\begin{equation}
\{Y(0),Y(1)\}
\perp\!\!\!\perp
A
\mid
\boldsymbol{X}.
\end{equation}
Thus, $\boldsymbol{X}$ is assumed to contain sufficient information to control
for confounding between treatment assignment and the outcome.
\end{assumption}

\begin{assumption}[Positivity]
\label{assump:positivity}
each individual has a positive probability of receiving either treatment level conditional on the observed covariates:
\begin{equation}
0
<
\pi(\boldsymbol{x})
<
1.
\end{equation}
This overlap condition ensures that the inverse-probability residual terms in the proposed EIF-based estimators are well defined and have controlled variance.
\end{assumption}

\subsection{Causal graph}
\begin{figure}[t]
\centering
\subfigure{
\centering
\includegraphics[width=1.8in]{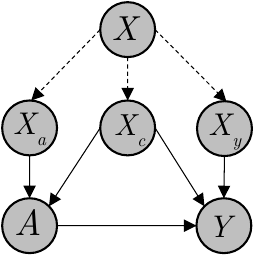}
}%
\caption{Causal Graph.}
\label{fig_parameter}
\end{figure}

Figure \ref{fig_parameter} illustrates the assumed causal structure and the role-specific decomposition of the observed covariates $\boldsymbol{X}$ into treatment-related covariates $\boldsymbol{X}_a$, confounders $\boldsymbol{X}_c$, and outcome-related covariates $\boldsymbol{X}_y$. Here, $\boldsymbol{X}_a$ affects treatment assignment $A$ but not the outcome directly, $\boldsymbol{X}_y$ affects the outcome $Y$ but not treatment
assignment, and $\boldsymbol{X}_c$ is a common cause of both $A$ and $Y$. Treatment $A$ subsequently affects $Y$. Accordingly, the propensity score is estimated from $(\boldsymbol{X}_a,\boldsymbol{X}_c)$, whereas the outcome model
is estimated from $(\boldsymbol{X}_c,\boldsymbol{X}_y,A)$. The dashed arrows represent the decomposition of the original covariates.

\subsection{Data Generation}
\label{app:data_simulation}
We generate synthetic observational data with nonlinear treatment assignment and outcome mechanisms. The simulation is designed to explicitly distinguish confounders, treatment-only predictors, and outcome-only predictors, allowing us to evaluate both propensity score estimation and heterogeneous stochastic effect estimation under a controlled data-generating process.

\paragraph{Covariates.}
We generate $n$ observations with $p=150$ covariates where we take the dimension of each variable component $d=50$ as an illustration. For each individual $i$, the covariate vector is sampled as
\begin{equation}
\boldsymbol{X}_i
\sim
\mathcal{N}(\boldsymbol{0},\boldsymbol{I}_{150}).
\end{equation}
The covariates are partitioned into three disjoint groups:
\[
\boldsymbol{X}_i
=
\left(
\boldsymbol{X}_{c,i},
\boldsymbol{X}_{a,i},
\boldsymbol{X}_{y,i}
\right),
\]
where $\boldsymbol{X}_{c,i}\in\mathbb{R}^{50}$ contains confounders that affect both treatment assignment and outcomes,
$\boldsymbol{X}_{a,i}\in\mathbb{R}^{50}$ contains treatment-predictive variables, and $\boldsymbol{X}_{y,i}\in\mathbb{R}^{50}$ contains outcome-predictive variables. Accordingly, we define
\[
\boldsymbol{X}_{A,i}
=
[\boldsymbol{X}_{c,i},\boldsymbol{X}_{a,i}]
\quad\text{and}\quad
\boldsymbol{X}_{Y,i}
=
[\boldsymbol{X}_{c,i},\boldsymbol{X}_{y,i}]
\]
as the inputs to the treatment and outcome mechanisms, respectively.

\paragraph{Treatment assignment.}
To generate a nonlinear observational treatment policy, we first sample
$\boldsymbol{w}_{A}\in\mathbb{R}^{100}$ and $b_A$ according to
\[
\boldsymbol{w}_{A}
\sim
\mathcal{N}(\boldsymbol{0},0.5^2\boldsymbol{I}_{100}),
\qquad
b_A\sim\mathcal{N}(0,1).
\]
These parameters are sampled once and then held fixed throughout data generation. The true propensity score is defined as
\begin{equation}
\pi(\boldsymbol{X}_i)
=
\sigma\left(
\tanh\left(
\boldsymbol{X}_{A,i}^{\top}\boldsymbol{w}_{A}+b_A
\right)
\right),
\label{eq:simulation_propensity}
\end{equation}
where $\sigma$ is the softmax function. Treatment is then sampled according to
\begin{equation}
A_i
\sim
\operatorname{Bernoulli}\left(\pi(\boldsymbol{X}_i)\right).
\end{equation}

\paragraph{Outcome generation.}
We independently sample two sets of outcome parameters:
\[
\boldsymbol{w}_{a}
\sim
\mathcal{N}(\boldsymbol{0},0.5^2\boldsymbol{I}_{100}),
\qquad
b_a\sim\mathcal{N}(0,1),
\qquad a\in\{0,1\}.
\]
The conditional mean potential outcomes are generated using nonlinear transformations:
\begin{equation}
\mu(\boldsymbol{X}_i,a)
=
5\tanh\left(
\boldsymbol{X}_{Y,i}^{\top}\boldsymbol{w}_{a}+b_a
\right),
\qquad a\in\{0,1\}.
\label{eq:simulation_outcome}
\end{equation}
The observed outcome is subsequently generated as
\begin{equation}
Y_i
=
A_i\mu(\boldsymbol{X}_i,1)
+
(1-A_i)\mu(\boldsymbol{X}_i,0)
+
\varepsilon_i,
\qquad
\varepsilon_i\sim\mathcal{N}(0,1).
\label{eq:simulation_observed_outcome}
\end{equation}
This construction induces nonlinear and heterogeneous conditional treatment
effects,
\[
\mu(\boldsymbol{X}_i,1)-\mu(\boldsymbol{X}_i,0),
\]
while preserving the distinct causal roles assigned to the three covariate groups.

\paragraph{Incremental intervention and ground-truth effects.}
We set the varying incremental intervention parameter $\delta$, then the resulting intervention policy is
\begin{equation}
q_{\delta}(\boldsymbol{X}_i)
=
\frac{
\delta\pi(\boldsymbol{X}_i)
}{
\delta\pi(\boldsymbol{X}_i)+1-\pi(\boldsymbol{X}_i)
}.
\end{equation}
Because both the propensity score and outcome functions are known in the
simulation, the ground-truth SCATE can be computed directly as
\begin{equation}
\begin{aligned}
\tau_{\mathrm{SCATE}}(\boldsymbol{X}_i)
&=
\psi(\boldsymbol{X}_i,q_\delta)
-
\psi(\boldsymbol{X}_i,\pi)\\
&=
\left\{
q_\delta(\boldsymbol{X}_i)-\pi(\boldsymbol{X}_i)
\right\}
\left\{
\mu(\boldsymbol{X}_i,1)-\mu(\boldsymbol{X}_i,0)
\right\}.
\end{aligned}
\label{eq:simulation_true_scate}
\end{equation}
The corresponding ground-truth SATE is approximated by the empirical average over the simulated population:
\begin{equation}
\tau_{\mathrm{SATE}}^{\mathrm{GT}}
=
\frac{1}{n}
\sum_{i=1}^{n}
\tau_{\mathrm{SCATE}}(\boldsymbol{X}_i).
\label{eq:simulation_true_sate}
\end{equation}
These known ground-truth quantities enable direct evaluation of both the population-level and heterogeneous stochastic treatment effect estimators.

\subsection{Detailed Proof Derivation}
Here we provide the detailed derivation of Eq.~(\ref{eq:known_ps_bias_decomposition}) and (\ref{eq_xi_derivation}).
Considering the population expectation of estimator $\hat{\tau}_{\mathrm{SATE}\text{-}\mathrm{R}}$ and Substituting
Eq.~\eqref{eq:def_error_known_ps} into Eq.~\eqref{eq:estimator_sate}, we obtain
\begin{equation}
\begin{aligned}
\hat{\tau}_{\mathrm{SATE}\text{-}\mathrm{R}}
&= \mathbb{E}[(\hat{q}_{\delta}(\boldsymbol{X})-\hat{\pi}(\boldsymbol{X}))\cdot (\hat{\mu}(\boldsymbol{X},1)\\
&\quad-\hat{\mu}(\boldsymbol{X},0)) + \xi_1-\xi_0]\\
    &=\mathbb{E}[(q_{\delta}(\boldsymbol{X})-\pi(\boldsymbol{X}))\cdot((\mu(\boldsymbol{X},1)+\Delta_1)\\
    & \quad -(\mu(\boldsymbol{X},0)+\Delta_0))+\xi_1-\xi_0]\\
    &=\mathbb{E}[(q_{\delta}(\boldsymbol{X})-\pi(\boldsymbol{X}))\cdot (\mu(\boldsymbol{X},1)-\mu(\boldsymbol{X},0))\\
    & \quad +(q_{\delta}(\boldsymbol{X})-\pi(\boldsymbol{X}))\cdot(\Delta_1-\Delta_0) + \xi_1-\xi_0)]\\
    & = \mathbb{E}[(q_{\delta}(\boldsymbol{X})-\pi(\boldsymbol{X}))\cdot (\mu(\boldsymbol{X},1)-\mu(\boldsymbol{X},0))]\\
    & + \mathbb{E}[(q_{\delta}(\boldsymbol{X})-\pi(\boldsymbol{X}))\cdot (\Delta_1-\Delta_0)] + \mathbb{E}[\xi_1-\xi_0],
\end{aligned}
\end{equation}
Then according to the definition of $\tau_{SATE}$, we have 
\begin{equation}
\hat{\tau}_{\mathrm{SATE}\text{-}\mathrm{R}}=\tau_{\mathrm{SATE}} + \mathbb{E}[(q_{\delta}(\boldsymbol{X})-\pi(\boldsymbol{X}))\cdot (\Delta_1-\Delta_0)] + \mathbb{E}[\xi_1-\xi_0]. 
\end{equation}
Thus, it remains to show that the residual correction term cancels the bias induced by the outcome regression errors. Using the definitions of $\xi_1$ and $\xi_0$, we can write
\begin{equation}
\begin{aligned}
&\mathbb{E}[\xi_1-\xi_0]\\
&= \mathbb{E}[\frac{A-\hat{\pi}(\boldsymbol{X})}{\hat{\pi}(\boldsymbol{X})\cdot(1-\hat{\pi}(\boldsymbol{X}))}\cdot (Y-\hat{\mu}(\boldsymbol{X},A))\cdot(\hat{q}_{\delta}(\boldsymbol{X})-\hat{\pi}(\boldsymbol{X}))]\\
&= \mathbb{E}[\frac{A-{\pi}(\boldsymbol{X})}{{\pi}(\boldsymbol{X})\cdot(1-{\pi}(\boldsymbol{X}))}\cdot (Y-\hat{\mu}(\boldsymbol{X},A))\cdot({q}_{\delta}(\boldsymbol{X})-{\pi}(\boldsymbol{X}))]\\
&= \mathbb{E}[\mathbb{E}_{A,Y|X}[\frac{A-{\pi}(\boldsymbol{X})}{{\pi}(\boldsymbol{X})\cdot(1-{\pi}(\boldsymbol{X}))}\cdot (Y-\hat{\mu}(\boldsymbol{X},A))\\
&\qquad \cdot({q}_{\delta}(\boldsymbol{X})-{\pi}(\boldsymbol{X}))|\boldsymbol{X}]]\\
& = \mathbb{E}[\pi(\boldsymbol{X})\cdot \frac{1-{\pi}(\boldsymbol{X})}{{\pi}(\boldsymbol{X})\cdot(1-{\pi}(\boldsymbol{X}))}\cdot({q}_{\delta}(\boldsymbol{X})-{\pi}(\boldsymbol{X})) \\ &\qquad\cdot
\mathbb{E}[Y-\hat{\mu}(\boldsymbol{X},1)|\boldsymbol{X},A=1]\\
&+(1-\pi(\boldsymbol{X}))\cdot \frac{-{\pi}(\boldsymbol{X})}{{\pi}(\boldsymbol{X})\cdot(1-{\pi}(\boldsymbol{X}))}\cdot({q}_{\delta}(\boldsymbol{X})-{\pi}(\boldsymbol{X}))\\ &\qquad \cdot \mathbb{E}[Y-\hat{\mu}(\boldsymbol{X},0)|\boldsymbol{X},A=0]]\\
& = \mathbb{E}[({q}_{\delta}(\boldsymbol{X})-{\pi}(\boldsymbol{X}))\cdot\mathbb{E}[Y-\hat{\mu}(\boldsymbol{X},1)|\boldsymbol{X},A=1] \\
&\qquad- ({q}_{\delta}(\boldsymbol{X})-{\pi}(\boldsymbol{X}))\cdot\mathbb{E}[Y-\hat{\mu}(\boldsymbol{X},0)|\boldsymbol{X},A=0]],
\end{aligned}
\end{equation}

\begin{algorithm}[!ht]
\caption{Cross-Fitted Estimation of SCATE}
\label{alg:scate_estimator}
\begin{algorithmic}[1]
\Require Observational data
$\mathcal{D}=\{(\boldsymbol{X}_i,A_i,Y_i)\}_{i=1}^{n}$;
incremental parameter $\delta>0$;
number of folds $K$;
nuisance learners for $\pi$ and $\mu$;
second-stage function class $\mathcal{G}$
\Ensure Estimated SCATE function
$\hat{\tau}_{\mathrm{SCATE}}(\boldsymbol{x})$

\State Randomly partition $\{1,\ldots,n\}$ into
$K$ folds $\mathcal{I}_1,\ldots,\mathcal{I}_K$

\For{$k=1,\ldots,K$}
    \State Define the training indices
    $\mathcal{I}_k^c=\{1,\ldots,n\}\setminus\mathcal{I}_k$

    \State Fit the nuisance functions on $\mathcal{I}_k^c$:
    \[
    \hat{\pi}^{(-k)}(\boldsymbol{x}),
    \qquad
    \hat{\mu}^{(-k)}(\boldsymbol{x},a),
    \quad a\in\{0,1\}
    \]

    \State Construct the fold-specific incremental policy:
    \[
    \hat q_{\delta}^{(-k)}(\boldsymbol{x})
    =
    \frac{\delta\hat{\pi}^{(-k)}(\boldsymbol{x})}
    {\delta\hat{\pi}^{(-k)}(\boldsymbol{x})
    +1-\hat{\pi}^{(-k)}(\boldsymbol{x})}
    \]

    \For{$i\in\mathcal{I}_k$}
        \For{$a\in\{0,1\}$}
            \State Set
            $\hat{\pi}^{(-k)}(1\mid\boldsymbol{X}_i)
            =\hat{\pi}^{(-k)}(\boldsymbol{X}_i)$ and
            $\hat{\pi}^{(-k)}(0\mid\boldsymbol{X}_i)
            =1-\hat{\pi}^{(-k)}(\boldsymbol{X}_i)$

            \State Compute
            \[
             \begin{aligned}
            \hat m_i^{(-k)}(a)
            =
            \frac{\mathbb{I}(A_i=a)}
            {\hat{\pi}^{(-k)}(a\mid\boldsymbol{X}_i)}
            \left\{Y_i-\hat{\mu}^{(-k)}(\boldsymbol{X}_i,a)\right\}
            \\+
            \hat{\mu}^{(-k)}(\boldsymbol{X}_i,a)
            \end{aligned}
            \]
            
        \EndFor

        \State Construct the cross-fitted pseudo-outcome:
        \[
        \begin{aligned}
        \hat{\phi}_{\mathrm{SCATE},i}^{(-k)}
        =
        \left\{
        \hat q_{\delta}^{(-k)}(\boldsymbol{X}_i)
        -
        \hat{\pi}^{(-k)}(\boldsymbol{X}_i)
        \right\}\\
       \cdot \left\{
        \hat m_i^{(-k)}(1)-\hat m_i^{(-k)}(0)
        \right\}
                \end{aligned}
        \]
    \EndFor
\EndFor

\State Fit the second-stage regression:
\[
\hat{\tau}_{\mathrm{SCATE}}
\in
\arg\min_{g\in\mathcal{G}}
\frac{1}{n}
\sum_{i=1}^{n}
\left\{
\hat{\phi}_{\mathrm{SCATE},i}^{(-k(i))}
-
g(\boldsymbol{X}_i)
\right\}^{2}
\]

\State \Return $\hat{\tau}_{\mathrm{SCATE}}(\boldsymbol{x})$
\end{algorithmic}
\end{algorithm}

\subsection{Cross-Fitted SCATE Estimation}
\label{scate_algorithm}

Algorithm~\ref{alg:scate_estimator} summarizes the complete procedure for estimating the SCATE function. Given the observational dataset
$\mathcal{D}=\{(\boldsymbol{X}_i,A_i,Y_i)\}_{i=1}^{n}$ and an incremental intervention parameter $\delta$, the procedure first partitions the data into $K$ folds. For each fold, the propensity score and outcome regression models are trained using the remaining observations. These nuisance estimates are then used to construct the fold-specific incremental intervention policy and EIF-based pseudo-outcomes.

After obtaining an out-of-fold pseudo-outcome for every observation, we regress the collected pseudo-outcomes on the covariates using a flexible second-stage learner. The resulting regression function is used as the final estimator $\hat{\tau}_{\mathrm{SCATE}}(\boldsymbol{x})$. This cross-fitting procedure ensures that the nuisance functions used to construct an observation's pseudo-outcome are estimated without using that observation, thereby reducing the impact of overfitting and sample reuse.


\subsection{Theorem under Unknown Propensity Score}
\begin{theorem}
\label{theo_no_unbiased}
\textbf{Non-identifiability under an unknown or misspecified observational policy.}
Suppose the observational treatment policy used to define the incremental intervention is unknown or misspecified. Then the SATE under the intended incremental propensity score intervention is not uniquely identified, and no estimator based only on the observed data can be unbiased for all possible underlying observational policies.
\end{theorem}

\begin{proof}
The SATE is defined relative to the observational treatment policy $\pi(\boldsymbol{x})$ through the incremental intervention policy $q_\delta(\boldsymbol{x})$. Consider two candidate observational policies $\pi_1(\boldsymbol{x})$ and $\pi_2(\boldsymbol{x})$ such that
\[
\pi_1(\boldsymbol{x}) \neq \pi_2(\boldsymbol{x})
\]
on a set of covariates with positive probability. Since the incremental intervention policy is a function of the observational propensity score, the corresponding stochastic policies are
\[
q_\delta^{(j)}(\boldsymbol{x})
=
\frac{\delta \pi_j(\boldsymbol{x})}
{\delta \pi_j(\boldsymbol{x})+1-\pi_j(\boldsymbol{x})},
\qquad j\in\{1,2\}.
\]
Thus, for $\delta\neq 1$, different observational policies generally induce different incremental intervention policies:
\begin{equation}
q_\delta^{(1)}(\boldsymbol{x})
\neq
q_\delta^{(2)}(\boldsymbol{x}).
\end{equation}

Even if the outcome regression $\mu(\boldsymbol{x},a)$ is fixed, the resulting stochastic average treatment effects are
\begin{equation}
\begin{aligned}
\tau_{\mathrm{SATE}}^{(j)}
&=
\mathbb{E}_{\boldsymbol{X}}
\left[
\left\{
q_\delta^{(j)}(\boldsymbol{X})
-
\pi_j(\boldsymbol{X})
\right\}
\left\{
\mu(\boldsymbol{X},1)-\mu(\boldsymbol{X},0)
\right\}
\right],
\\&j\in\{1,2\}.
\end{aligned}
\end{equation}
Since both $q_\delta^{(j)}$ and $\pi_j$ depend on the candidate observational policy, we generally have
\begin{equation}
\tau_{\mathrm{SATE}}^{(1)}
\neq
\tau_{\mathrm{SATE}}^{(2)}.
\end{equation}

Therefore, if the observational policy is unknown or misspecified, the target SATE is not uniquely determined by the remaining nuisance components. Suppose, for contradiction, that there exists an estimator $\hat{\tau}$ based only on the observed data that is unbiased for the true SATE under every possible observational policy. Then the same estimator would need to satisfy
\begin{equation}
\mathbb{E}[\hat{\tau}]
=
\tau_{\mathrm{SATE}}^{(1)}
\quad \text{and} \quad
\mathbb{E}[\hat{\tau}]
=
\tau_{\mathrm{SATE}}^{(2)}.
\end{equation}
This is impossible whenever
$\tau_{\mathrm{SATE}}^{(1)}\neq \tau_{\mathrm{SATE}}^{(2)}$.
Hence, without correctly identifying the observational policy, no estimator based only on the observed data can be unbiased for the intended SATE uniformly over possible policies.
\end{proof}

\textbf{EIF derivation with unknown propensity}. Eq.(6) gives the EIF for known propensity, it is for motivating our residual-corrected estimators. When the propensity score is unknown, the full EIF requires adding:
\begin{equation}
    \begin{aligned}
C_{\delta}(Z)=(\frac{\delta}{[1+(\delta-1)\pi(X)]^2}-1)\\\cdot
(\mu(X,1)-\mu(X,0))(A-\pi(X)).
    \end{aligned}
\end{equation}

\subsection{Policy Evaluation of SCATE on the Jobs Dataset}
\label{subsec:jobs_scate}

Since the Jobs dataset contains no individual-level counterfactual outcomes, the ground-truth SCATE and its estimation error cannot be directly evaluated. We therefore assess whether the estimated heterogeneous effects induce useful
treatment decisions. In particular, we convert the estimated SCATE into an individualized job-training policy and evaluate its policy risk on the randomized subset of the Jobs test data. Randomization allows the observed outcomes of individuals whose factual treatments agree with the learned policy to be used for estimating the corresponding policy value.

\paragraph{Policy construction.}
Recall that
\[
\tau_{\mathrm{SCATE},\delta}(\boldsymbol{x})
=
\{q_\delta(\boldsymbol{x})-\pi(\boldsymbol{x})\}
\{\mu(\boldsymbol{x},1)-\mu(\boldsymbol{x},0)\}.
\]
When $\delta>1$, the first term is positive, and the sign of SCATE therefore
agrees with the sign of the conditional treatment effect. When $\delta<1$, the
first term is negative and the sign is reversed. We consequently define the
treatment policy induced by an SCATE estimator as
\begin{equation}
\hat g_\delta(\boldsymbol{x})
=
\begin{cases}
\mathbb{I}\{
\hat\tau_{\mathrm{SCATE},\delta}(\boldsymbol{x})>0
\},
& \delta>1,\\[2mm]
\mathbb{I}\{
\hat\tau_{\mathrm{SCATE},\delta}(\boldsymbol{x})<0
\},
& \delta<1.
\end{cases}
\label{eq:jobs_scate_policy}
\end{equation}
Thus, $\hat g_\delta(\boldsymbol{x})=1$ indicates that the estimated effect
supports assigning job training to an individual with covariates
$\boldsymbol{x}$. We exclude $\delta=1$, since it corresponds to the
observational policy and yields zero SCATE by construction.

\begin{table*}[t]
\centering
\caption{Policy risk on the JOBS randomized test subset. Lower is better.
Bold values indicate the better estimator within each split.}
\label{tab:jobs_policy_risk}
\scalebox{1.0}{
\begin{tabular}{c cc cc cc cc}
\toprule
& \multicolumn{2}{c}{Split 0}
& \multicolumn{2}{c}{Split 1}
& \multicolumn{2}{c}{Split 2}
& \multicolumn{2}{c}{Average}\\
\cmidrule(lr){2-3}
\cmidrule(lr){4-5}
\cmidrule(lr){6-7}
\cmidrule(lr){8-9}
$\delta$
& CF-EIF & Plug-in
& CF-EIF & Plug-in
& CF-EIF & Plug-in
& CF-EIF & Plug-in\\
\midrule
0.50
& \textbf{0.2158} & 0.3403
& \textbf{0.2531} & 0.2621
& \textbf{0.2282} & 0.2627
& \textbf{0.2324} & 0.2884\\
0.75
& \textbf{0.3095} & 0.3403
& \textbf{0.1500} & 0.2621
& \textbf{0.2456} & 0.2627
& \textbf{0.2350} & 0.2884\\
1.50
& \textbf{0.2296} & 0.3403
& 0.2982 & \textbf{0.2621}
& \textbf{0.2384} & 0.2627
& \textbf{0.2554} & 0.2884\\
2.00
& \textbf{0.2019} & 0.3403
& \textbf{0.2391} & 0.2621
& \textbf{0.2448} & 0.2627
& \textbf{0.2286} & 0.2884\\
3.00
& \textbf{0.2194} & 0.3403
& \textbf{0.1918} & 0.2621
& 0.2988 & \textbf{0.2627}
& \textbf{0.2367} & 0.2884\\
\bottomrule
\end{tabular}
}
\end{table*}

\paragraph{Policy value and policy risk.}
Let $R_i=1$ indicate that test observation $i$ belongs to the randomized JOBS
subset, and let $n_R=\sum_i\mathbb{I}(R_i=1)$. The proportion assigned to
training by the estimated policy is
\begin{equation}
\hat p_g
=
\frac{1}{n_R}
\sum_{i:R_i=1}
\hat g_\delta(\boldsymbol{X}_i).
\end{equation}
We estimate the outcome under the recommended treatment and control decisions
as
\begin{equation}
\hat\mu_{1,g}
=
\frac{
\sum_i
\mathbb{I}\{R_i=1,A_i=1,\hat g_\delta(\boldsymbol{X}_i)=1\}Y_i
}{
\sum_i
\mathbb{I}\{R_i=1,A_i=1,\hat g_\delta(\boldsymbol{X}_i)=1\}
},
\end{equation}
and
\begin{equation}
\hat\mu_{0,g}
=
\frac{
\sum_i
\mathbb{I}\{R_i=1,A_i=0,\hat g_\delta(\boldsymbol{X}_i)=0\}Y_i
}{
\sum_i
\mathbb{I}\{R_i=1,A_i=0,\hat g_\delta(\boldsymbol{X}_i)=0\}
}.
\end{equation}
The estimated policy value and policy risk are then
\begin{equation}
\widehat V(\hat g_\delta)
=
\hat p_g\hat\mu_{1,g}
+
(1-\hat p_g)\hat\mu_{0,g},
\qquad
\widehat R_{\mathrm{pol}}(\hat g_\delta)
=
1-\widehat V(\hat g_\delta).
\label{eq:jobs_policy_risk}
\end{equation}
Because $Y=1$ represents employment, a higher policy value and hence a lower
policy risk indicate a more effective job-training policy. For a boundary
policy that assigns treatment to no one or everyone, the policy value reduces
to the observed mean outcome among randomized controls or treated individuals,
respectively.

\paragraph{Results.}
Table~\ref{tab:jobs_policy_risk} compares the policies induced by the proposed cross-fitted EIF estimator (\textsc{CF-EIF}) and the direct plug-in estimator over three predefined data splits. All values are computed exclusively on the held-out randomized subset, and lower policy risk indicates a better job-training policy.

The policy induced by \textsc{CF-EIF} achieves a lower average policy risk than the plug-in policy across all intervention strengths and outperforms it in 13 of the 15 split and strength-specific comparisons. The improvement is particularly consistent at $\delta=2$, corresponding to a doubling of the job-training odds:
\textsc{CF-EIF} reduces the average policy risk from $0.2884$ to $0.2286$, a relative reduction of approximately $20.7\%$, while outperforming the plug-in estimator in all three splits. These results suggest that the proposed cross-fitted EIF regression captures treatment effect heterogeneity that leads to more effective individualized job-training decisions.

The plug-in policy risk remains constant across different values of $\delta$ because, after accounting for the intervention direction, its treatment decision is determined solely by the sign of $\hat\mu(\boldsymbol{x},1)-\hat\mu(\boldsymbol{x},0)$. In contrast, the \textsc{CF-EIF} policy is constructed from the conditionally regressed EIF pseudo-outcome, which incorporates observed outcome residuals and reduces its dependence on direct nuisance-function substitution. Although the plug-in policy performs better in two individual settings, the consistently lower average risk of \textsc{CF-EIF} demonstrates the practical value of combining EIF correction with cross-fitted regression. Overall, the policy-risk analysis provides real-world evidence that the proposed SCATE estimator can support more effective treatment decisions when individual counterfactual outcomes are
unavailable.

\subsection{Role of Different Components}
 Prediction losses and MI regularization actually provide a role-informed inductive bias for nuisance estimation. We also add ablations removing role-specific decomposition and MI regularization, which demonstrate their effectiveness:
 \begin{table}[h!]
    \centering
    \renewcommand{\arraystretch}{1.2}
    \caption{Ablation for $\delta=2,\,d=30$}
    \begin{tabular}{lcc}
        \toprule
        \textbf{Model}
        & $\epsilon_{MSE}$
        & $\epsilon_{MAE}$ \\
        \midrule
        w/o treat.loss & 1.0439 & 0.2275 \\
        \midrule
        w/o Decomp     & 0.6902 & 0.0807 \\
        \midrule
        w/o MI         & 0.5124 & 0.1070 \\
        \midrule
        \textbf{Original}
        & \textbf{0.4881}
        & \textbf{0.0182} \\
        \bottomrule
    \end{tabular}
\end{table}

\subsection{Added Benchmark and Baselines}
First, we added SCATE EIF pseudo-outcome regression with DRCFR \cite{hassanpour2019learning} and MIM-DRCFR \cite{cheng2022learning}. We implemented MIM-DRCFR on DRCFR as we could not locate the official code. Its comparable performance is within our EIF framework; results support MI regularization:
\begin{table}[h!]
    \centering
    \renewcommand{\arraystretch}{1.2}
    \caption{Comparision with added baselines.}
    \begin{tabular}{lcc}
        \toprule
        \textbf{Model} & $\epsilon_{MSE}$ & $\epsilon_{MAE}$ \\
        \midrule
        EIF-MIMDRCFR & 0.4910 & 0.0317 \\
        \midrule
        EIF-DRCFR & 0.5213 & 0.0938 \\
        \midrule
        \textbf{Ours} & \textbf{0.4881} & \textbf{0.0182} \\
        \bottomrule
    \end{tabular}
\end{table}
Also, we additionally evaluated SCATE on ACIC 2016 \cite{dorie2019automated}, which demonstrates the superiority of our estimator:
\begin{table}[h!]
    \centering
    \caption{Added results on ACIC 2016.}
    \renewcommand{\arraystretch}{1.2}
    \begin{tabular}{lcccc}
        \toprule
        $\boldsymbol{\delta}$
        & \textbf{1.5}
        & \textbf{2}
        & \textbf{2.5}
        & $\mathbf{3}\;(\epsilon_{MSE})$ \\
        \midrule
        Direct-EIF & 0.2271 & 0.6920 & 1.2376 & 1.7993 \\
        \midrule
        Direct-PI  & 0.0945 & 0.2966 & 0.5401 & 0.7944 \\
        \midrule
        PI-Reg     & 0.0872 & 0.2621 & 0.4616 & 0.6592 \\
        \midrule
        \textbf{Ours}
        & \textbf{0.0749}
        & \textbf{0.2361}
        & \textbf{0.4361}
        & \textbf{0.6391} \\
        \bottomrule
    \end{tabular}
\end{table}

\subsection{Related works}
\label{sec:related_work}

\paragraph{Stochastic and modified interventions.}
Most classical causal estimands compare outcomes under static or dynamic interventions that deterministically assign treatment. Stochastic interventions instead replace the observational treatment mechanism with a counterfactual treatment distribution, providing a more realistic description of policies
that encourage, discourage, or redistribute treatment. Early work formalized population intervention effects under stochastic policies and developed IPTW, augmented IPTW, and targeted maximum likelihood estimators \cite{munoz2012population}. Related frameworks include interventions that modify the treatment actually received \cite{haneuse2013estimation}, interventions
depending on the natural treatment value \cite{young2014identification}, and longitudinal modified treatment policies for continuous and time-varying exposures \cite{diaz2023nonparametric}. From a graphical perspective,
\cite{correa2020calculus} developed a calculus for identifying effects of general conditional and stochastic policies from observational and surrogate experimental data.

\paragraph{Estimation under stochastic interventions.}
A substantial literature has developed semiparametric and machine-learning estimators for stochastic intervention effects. These methods commonly combine outcome regression, treatment mechanism estimation, and efficient influence functions to construct one-step or targeted estimators. Extensions have considered stochastic mediation effects \cite{diaz2020causal}, stochastic interventional direct and indirect effects in the presence of intermediate confounding \cite{hejazi2023nonparametric}, and efficient
inference under two-phase sampling with applications to vaccine trials \cite{hejazi2021efficient}. Modified and shift interventions have also been studied for continuous treatments and settings in which policy changes depend on naturally observed treatment values \cite{haneuse2013estimation,young2014identification,diaz2023nonparametric}. Together, these studies demonstrate how stochastic policies can improve practical relevance while remaining compatible with flexible nuisance estimation.

\paragraph{Incremental propensity score interventions.}
Incremental propensity score interventions form an important subclass of stochastic interventions. Rather than assigning treatment deterministically, they multiply each individual's observational odds of treatment by a user-specified factor \cite{kennedy2019nonparametric}. Because the shifted policy remains anchored to the observational propensity score, incremental effects can be identified without the conventional positivity requirement needed for deterministic ATEs. Kennedy developed identification results, nonparametric efficiency theory, and machine-learning-compatible estimators for average incremental effects \cite{kennedy2019nonparametric}; a broader review is provided by \cite{bonvini2023incremental}. Subsequent work has studied time-fixed exposures \cite{naimi2021incremental}, longitudinal settings with dropout and many treatment occasions \cite{kim2021incremental}, time-varying effects in pregnancy studies \cite{rudolph2023estimation}, policies under resource constraints \cite{sarvet2023longitudinal}, survival outcomes under interventions depending on the observed treatment process \cite{wen2023intervention}, and incremental interventions for multisite time series \cite{wu2024assessing}.

\paragraph{Heterogeneous incremental effects.}
Influence-function-based pseudo-outcome regression has been widely used for heterogeneous treatment effect estimation, with cross-fitting providing theoretical protection against overfitting of nuisance functions \cite{kennedy2023towards}. Building on this idea, \cite{mcclean2024nonparametric} introduced conditional incremental effects, including conditional incremental contrasts and derivatives, and proposed
projection-based and nonparametric influence-function learners. Our work builds on this literature by focusing specifically on the contrast between an incremental policy and the observational policy. SATE summarizes this policy-relative contrast at the population level, while SCATE characterizes the same contrast across covariate profiles; in particular, SCATE is closely related to a conditional incremental contrast with one intervention fixed at $\delta=1$. We further investigate known and estimated propensity score settings and introduce role-specific representation learning for separating treatment-predictive, outcome-predictive, and confounding information before EIF-based SATE estimation and cross-fitted SCATE regression.
\subsection{Computing Infrastructure}
We use the Adam as the optimizer to train the models. All codes are implemented in Python, the deep learning framework we adopt in this work is Pytorch. And we use Intel(R) Xeon(R) Gold 5120 CPU @ 2.20GHz and 512G, NVIDIA TITAN RTX GPU @24 GB. 
\end{document}